\documentclass[conference]{ieeeconf}
\usepackage{cite}
\usepackage{amsmath,amssymb,amsfonts}
\usepackage{subcaption}
\usepackage{graphicx}
\usepackage{booktabs}
\usepackage{array}
\usepackage{caption}
\begin{document}

\title{A Differentiable Algebraic Connectivity-Aware Ergodic Swarm Control}
\author{Ahalya Prabhakar}

\maketitle

\begin{abstract}
Autonomous exploration with robot swarms in unknown environments requires balancing efficient information gathering with maintaining communication connectivity among agents.
In this paper, we propose a novel swarm control algorithm for information gathering that maintains connectivity through graph spectral theory and algebraic connectivity regularization. The proposed approach leverages a relaxation on graph algebraic connectivity, or Fiedler value, making it smoothly differentiable and flexibly optimizes graph connectivity. The resulting approach enables swarms to alter network formations in-situ without compromising information gathering or imposing strict networking constraints.
We demonstrate the method is able to maintain reliable information gathering when compared to baseline methods that have rigid multi-robot graph networking in simulation.
Last, we characterize the effects of communication bandwidth and swarm size on swarm exploration under varying exploratory target conditions.
\end{abstract}

\section{Introduction}

Robotic swarms can rapidly cover and explore large environments to automate information gathering.
These capabilities are critical for a variety of applications, including infrastructure inspection, mapping and exploration, environmental monitoring, search and rescue, and disaster response \cite{murphy_human-robot_2004, dahiya_survey_2023, scholtz_evaluation_2004}. However, robot swarms are often limited by their ability to network and communicate in a seamless manner with one another, often conflicting exploration and communication objectives, and sacrificing the efficiency of the team. As robot swarms disperse to gather information, communication links deteriorate and network partitions become increasingly likely.
Designing swarm control policies that optimize information gain, while ensuring connectivity without imposing limits on swarm behaviors remains an open challenge.

What makes the problem of network optimization within information gathering challenging is that network descriptions are discrete, non-differentiable structures in nature.
Methods that attempt to solve this problem impose specific formation constraints or distance constraints to maintain connectivity \cite{li_bounded_2013, yang_minimally_2023,Luo-2020-119876} or force individual robots to pass through some base ~\cite{marchukov_communication-aware_2017, silva2024}.
These approaches often result in conservative information gathering behaviors, where connectivity impedes the mission objective and heuristic tuning is needed to generate desired behaviors.
A promising direction is graph-based network optimization which leverages the algebraic structure of networks to induce a desired network priority~\cite{michael_maintaining_2009, capelli_connectivity_2020}.
However, the discrete and non-differentiable nature of graphs makes continuous global network optimization challenging to integrate into off-the-shelf optimization solvers.

\begin{figure}[t]
    \centering
    \begin{subfigure}[b]{\linewidth}
        \centering
                \includegraphics[width=\linewidth]{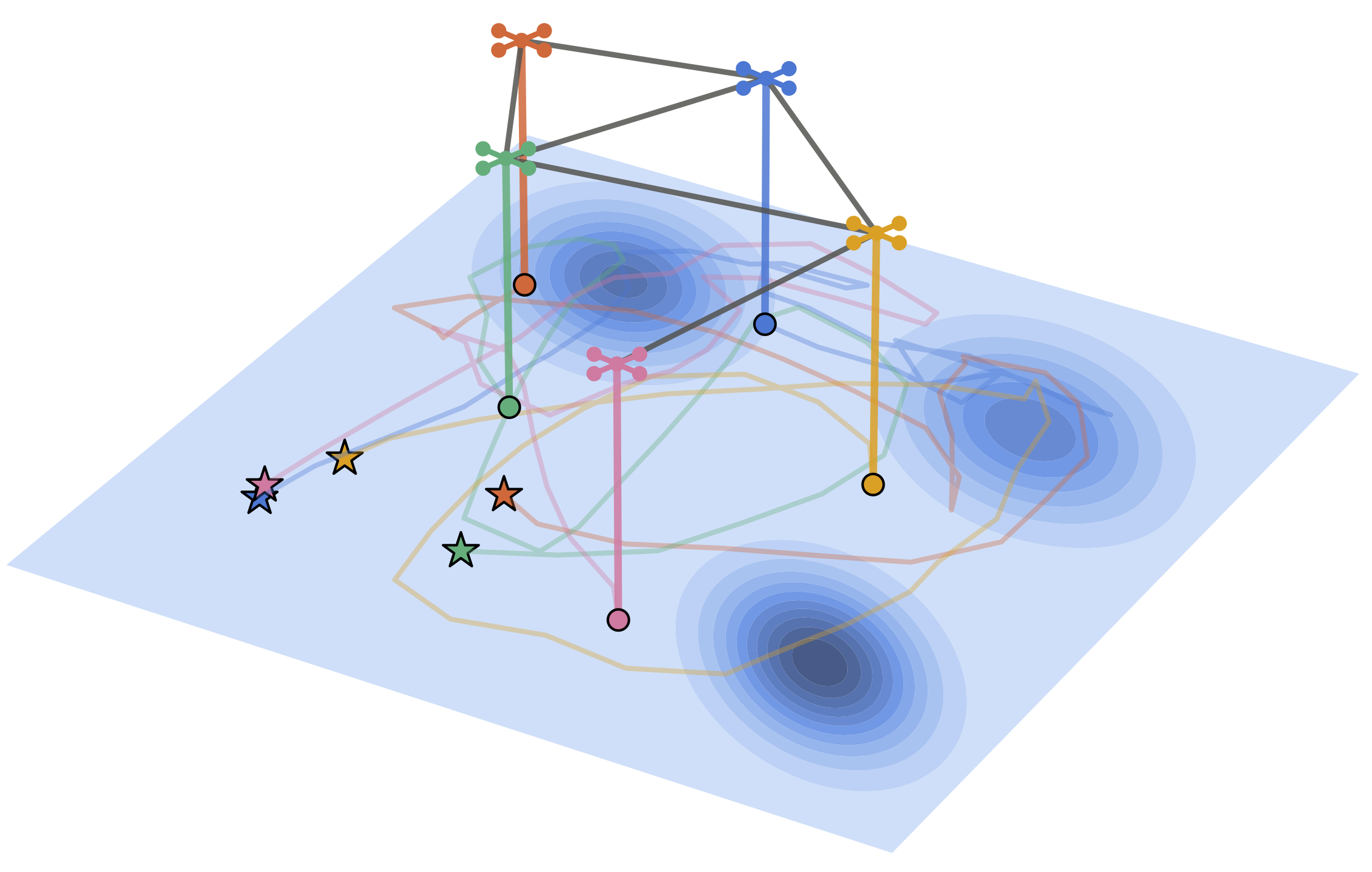}
        \label{fig:banner-left}
    \end{subfigure}
    \caption{Overview of the proposed approach. The figure shows the impact of the proposed connectivity method and the relationship to the overall exploration task.}
        \vspace{-10mm}
    \label{fig:banner}

\end{figure}
Thus, the focus of this paper seeks to develop a continuous and differentiable graph-based relaxation that is amenable to multi-robot trajectory optimization for information gathering.
We focus our efforts on developing the proposed network optimization for information gathering via ergodic exploration which has been a popular method for persistent information gathering that is readily integrated into nonlinear optimization forms~\cite{miller_ergodic_2016, prabhakar_ergodic_2020, hughes_ergodic_2025}.
To enforce network communication constraints, we adopt a variation of the Fiedler value which quantifies the connectivity of the multi-robot graph network.
The key variation in this work is a differentiable relaxation of the Fiedler value that allows us to embed connectivity directly as a strict constraint.
The resulting trajectory optimization enables continuous and persistent information gathering while smoothly evolving the network graph between robots, ensuring that the communication structure remains connected with freely flowing robots.

In summary, the contributions of this paper are
\begin{itemize}
    \item a differentiable relaxation of the Fiedler value for multi-robot ergodic trajectory optimization;
    \item demonstration of dynamic multi-agent network optimization that is necessary for persistent coverage problems; and
    \item an analysis of the exploration-connectivity tradeoff across swarm communication conditions.
\end{itemize}

The remainder of this paper is organized as follows. Section II reviews related work. Section III provides preliminaries on spectral graph theory and ergodic exploration. Section IV presents the proposed connectivity-aware control formulation. Section V describes the experimental setup and simulation results, followed by conclusions in Section VI.
\section{Related Work}

\begin{figure*}[tb]
     \centering
          \includegraphics[width= \linewidth]{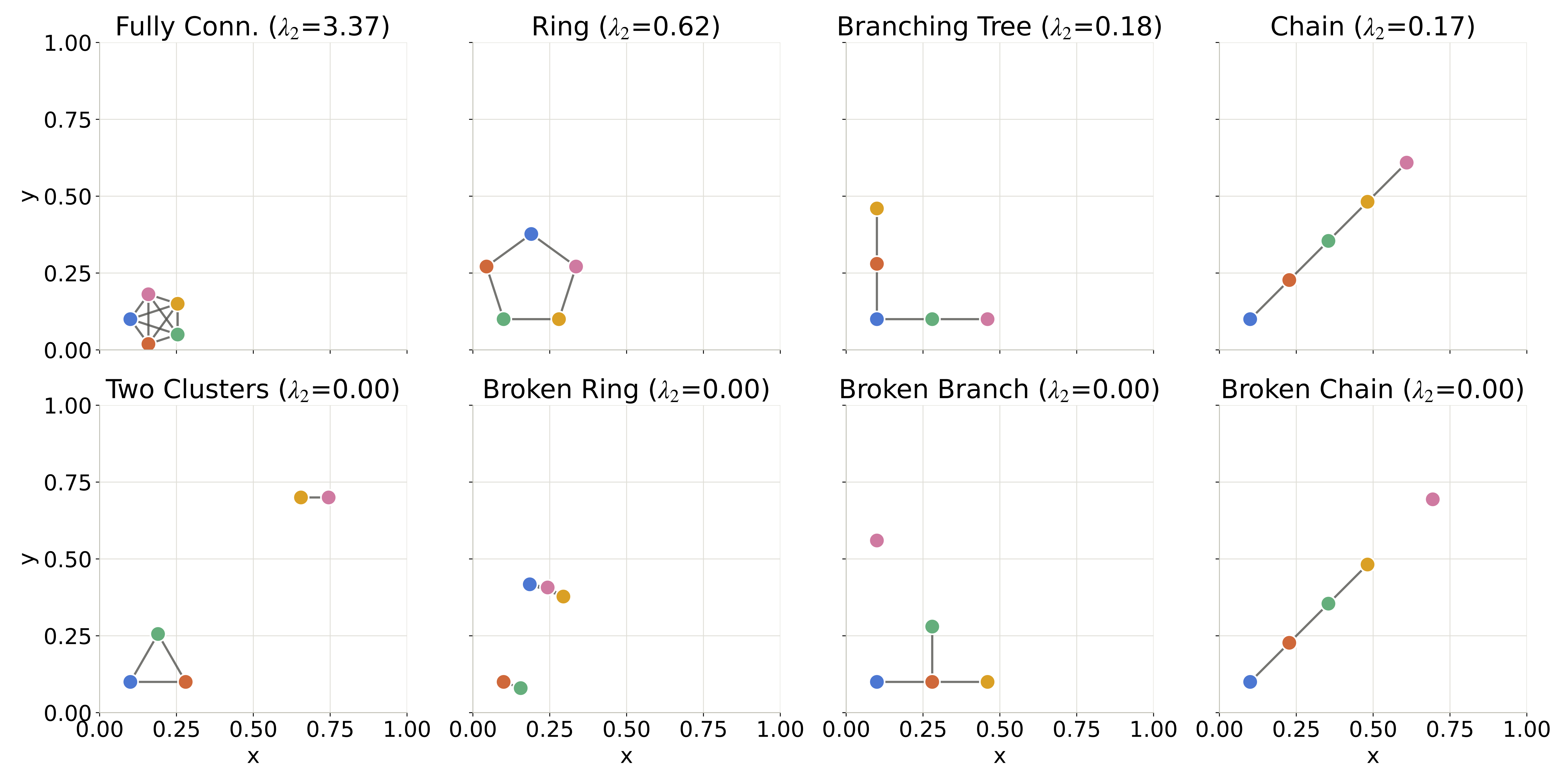}
     \caption{Validation of Fiedler value representation of communication connectivity. (Top Row) Fiedler value $\lambda_2 > 0$ for all swarm communication topologies that are connected regardless of formation. Topologies with stronger connectivity have a higher Fiedler value (Bottom Row) Swarms with disconnected agents or clusters have $\lambda_2=0$ regardless of type of disconnection, indicating the distance between the two agents exceeds their combined communication radii ($d = 2r$).}
     \label{fig:fiedler-formations}
 \end{figure*}
\subsection{Connectivity maintenance for Multi-Robot Control}

 Maintaining communication connectivity is a fundamental consideration in multi-robot systems, particularly for tasks requiring coordinated operation, centralized planning, or human supervision \cite{kolling_human_2016, murphy_human-robot_2004}. Connectivity-aware control methods have incorporated communication constraints into formation control, coverage, consensus, and trajectory optimization.
Existing approaches have maintained connectivity through explicit distance constraints, potential-field methods, barrier functions, or prescribed communication topologies \cite{zavlanos_potential_2007, michael_maintaining_2009, capelli_connectivity_2020, saboia_achord_2022, Luo-2020-119876, yang_minimally_2023}. While effective, these approaches can impose local pairwise constraints or restrict the allowable swarm configurations, potentially limiting the robots' ability to explore spatially distributed objectives.

Spectral graph theory provides an alternative approach by characterizing global graph connectivity through the eigenvalues of the graph Laplacian\cite{chung_spectral_1996, boyd_convex_2007}. In particular, the Fiedler value, or algebraic connectivity, has been used to maintain connectivity in multi-robot systems through optimization and control formulations \cite{fiedler_regularization,tam_fiedler_2020}.
These methods demonstrate the utility of algebraic connectivity as a global connectivity measure; however, connectivity has typically been considered independently of ergodic, information-driven exploration objectives.

Our work integrates Fiedler-value-based connectivity regularization directly with a collective ergodic exploration objective, enabling the swarm to balance spatial exploration with communication requirements. In contrast to approaches that explicitly assign regions or impose formation structures, our formulation allows the spatial arrangement of the swarm to emerge from the collective exploration objective and connectivity constraints directly in the trajectory optimization.

\subsection{Multi-Robot Information Gathering}

Ergodic control provides a framework for information-driven exploration in which trajectories allocate sensing effort according to a target spatial distribution, making it well suited to search, monitoring, and active sensing tasks \cite{mathew_metrics_2011, miller_ergodic_2016, ivic_ergodicity-based_2017, matsuno_spectral-based_2022}. Fourier- and other kernel-based formulations have been extended to multi-agent systems for collective information gathering \cite{mathew_metrics_2011, meyer_scale-invariant_2023, prabhakar_ergodic_2020, popovic_measuring_2023, matsuno_spectral-based_2022}, but generally do not explicitly enforce connectivity during exploration.

Recent work has incorporated communication requirements into multi-robot ergodic exploration through probabilistic, intermittent, and periodic connectivity formulations \cite{liu_multi-robot_2025, taylor_safe_2024}. These approaches demonstrate the integration of communication and ergodic objectives, but do not enforce connectivity of the instantaneous multi-robot communication graph throughout exploration and may require predefined temporal or pairwise connection requirements.

In contrast, we formulate connectivity as a differentiable swarm-level constraint based on the algebraic connectivity of the communication graph, allowing the swarm topology to emerge during trajectory optimization without prescribing specific formations or connection schedules. We further extend the sampling-based ergodic formulation of \cite{hughes_ergodic_2025} to the multi-agent setting by evaluating the collective sampling behavior of the swarm, enabling exploration and connectivity to be jointly optimized within a unified framework.

 \begin{figure}
     \centering
          \includegraphics[width=\linewidth]{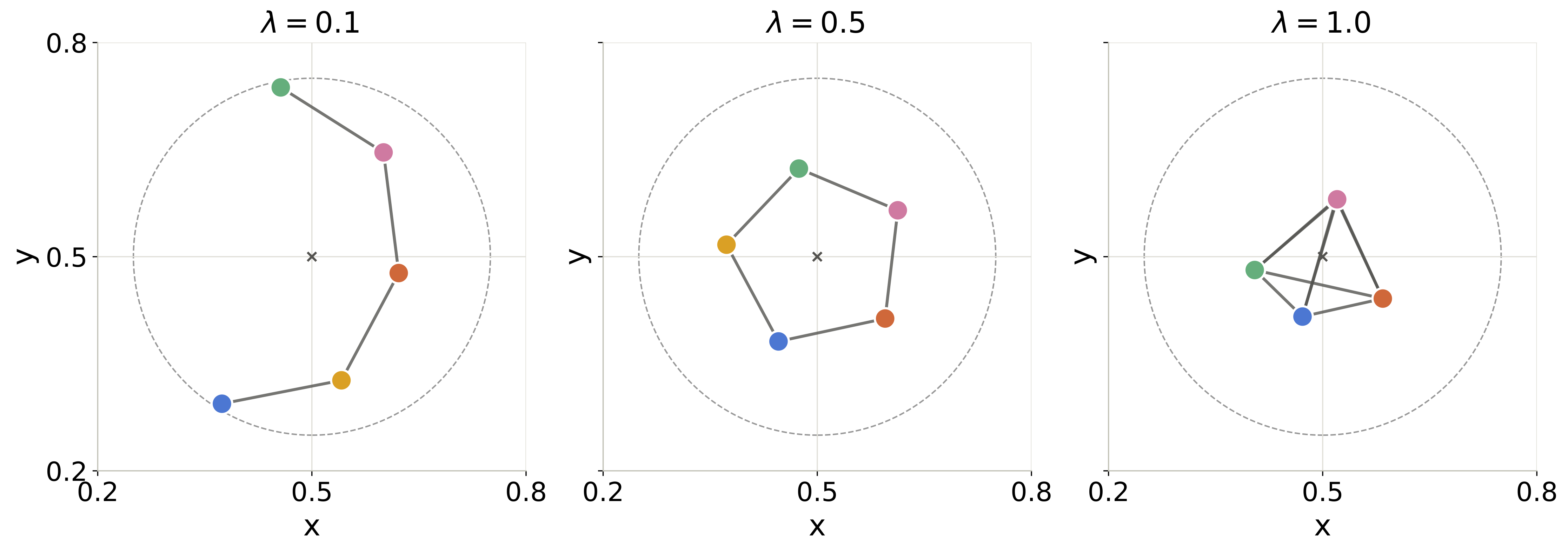}
     \caption{Effect of minimum Fiedler value $\lambda_{\textrm{min}}$ choice in constraint optimization determines level of connectivity imposed on swarm topology in optimization. Higher $\lambda_{\textrm{min}}$ requires stronger connectivity (i.e., graphs that are less vulnerable to disconnection via cuts). }
     \label{fig:lambda-min}
     \vspace{-5mm}
 \end{figure}
 \section{Preliminaries}
 \subsection{Problem Formulation}
We consider a swarm of $N$ robots operating within a bounded workspace
$\mathcal{W}\subset\mathbb{R}^{d}$, where $d$ denotes the dimensionality
of the workspace. The state of robot $i$ at time $t$ is denoted by
$\mathbf{x}_i(t)\in\mathcal{W}$, with trajectory
$\mathbf{x}_i(\cdot):[0,T]\rightarrow\mathcal{W}$ over a finite time
horizon $t\in[0,T]$. The collective swarm state is represented by
\begin{equation}
    \mathbf{X}(t)
    =
    \begin{bmatrix}
        \mathbf{x}_1(t)^\top &
        \cdots &
        \mathbf{x}_N(t)^\top
    \end{bmatrix}^\top
    \in\mathcal{X},
\end{equation}
where
$\mathcal{X}=\mathcal{W}^{N}\subset\mathbb{R}^{Nd}$ denotes the
collective swarm state space.

For trajectory optimization, we discretize the finite time horizon into
$K+1$ timesteps $t_k$, $k=0,\ldots,K$, and denote the state of robot $i$
at timestep $k$ by
\begin{equation}
    \mathbf{x}_{i,k}:=\mathbf{x}_i(t_k).
\end{equation}
The corresponding collective swarm state at timestep $k$ is
\begin{equation}
    \mathbf{X}_k
    =
    \begin{bmatrix}
        \mathbf{x}_{1,k}^{\top} &
        \cdots &
        \mathbf{x}_{N,k}^{\top}
    \end{bmatrix}^{\top},
\end{equation}
and the complete swarm trajectory is denoted by
\begin{equation}
    \mathbf{X}_{0:K}
    =
    \{\mathbf{X}_k\}_{k=0}^{K}.
\end{equation}

Rather than explicitly modeling robot control inputs, we directly optimize
the sequence of robot states.
We define the inter-timestep displacement of robot $i$ as
\begin{equation}
    \Delta\mathbf{x}_{i,k}
    =
    \mathbf{x}_{i,k+1}-\mathbf{x}_{i,k},
    \qquad k=0,\ldots,K-1.
\end{equation}
Robot motion is constrained by imposing a maximum allowable displacement
between successive timesteps,
\begin{equation}
    \left\|\Delta\mathbf{x}_{i,k}\right\|_2^2
    \leq
    \epsilon_{\mathrm{dist}}^2,
    \qquad
    i=1,\ldots,N,\quad k=0,\ldots,K-1,
\end{equation}
where $\epsilon_{\mathrm{dist}}>0$ denotes the maximum allowable
inter-timestep displacement.

To additionally discourage excessive robot motion, we define a displacement
cost over the collective swarm trajectory as
\begin{equation}
    J_{\mathrm{disp}}(\mathbf{X}_{0:K})
    =
    \sum_{i=1}^{N}
    \sum_{k=0}^{K-1}
    \left\|\Delta\mathbf{x}_{i,k}\right\|_2^2.
\end{equation}
The displacement constraint therefore limits the maximum motion permitted
between consecutive timesteps, while $J_{\mathrm{disp}}$ penalizes the
cumulative motion of the swarm over the complete trajectory.

Given an information-gathering objective $\mathcal{I}(\mathbf{X}_{[0,T]})$ defined over the collective swarm trajectory $\mathbf{X}_{[0,T]}$, the goal is to generate a swarm trajectory that minimizes the information-gathering objective while maintaining a minimum level of network connectivity throughout the time horizon $t\in[0,T]$. Let $\lambda:\mathcal{X}\rightarrow\mathbb{R}$ denote a connectivity measure defined as a function of the collective swarm state, and let $\lambda_{\min}$ denote the minimum required level of network connectivity. The connectivity requirement is therefore expressed as
\begin{equation}
\lambda(\mathbf{X}(t)) \geq \lambda_{\min}, \qquad \forall t\in[0,T].
\end{equation}
The general information-gathering problem can then be formulated as
\begin{equation}
\begin{aligned}
\min_{\mathbf{X}_{[0,T]}} \quad & \mathcal{I}(\mathbf{X}_{[0,T]}) + J_{\mathrm{motion}}(\mathbf{X}_{[0,T]}) \\ \text{s.t.} \quad & \mathbf{X}(0)=\mathbf{X}_0, \\ & \mathbf{X}(t)\in\mathcal{X}, && \forall t\in[0,T], \\ & \lambda(\mathbf{X}(t))\geq\lambda_{\min}, && \forall t\in[0,T], \end{aligned}
\label{eq:general_problem}
\end{equation} where $J_{\mathrm{motion}}(\mathbf{X}_{[0,T]})$ denotes a general motion cost imposed on the swarm trajectory. In this work, the information-gathering objective is instantiated using ergodic exploration, while the connectivity measure is defined using the algebraic connectivity of the swarm communication graph. The trajectory is optimized directly over a discrete sequence of swarm states, with inter-timestep displacement used to penalize and constrain robot motion. These components are introduced in the following sections.

\begin{figure}[bth]
    \centering
        \includegraphics[width=\linewidth]{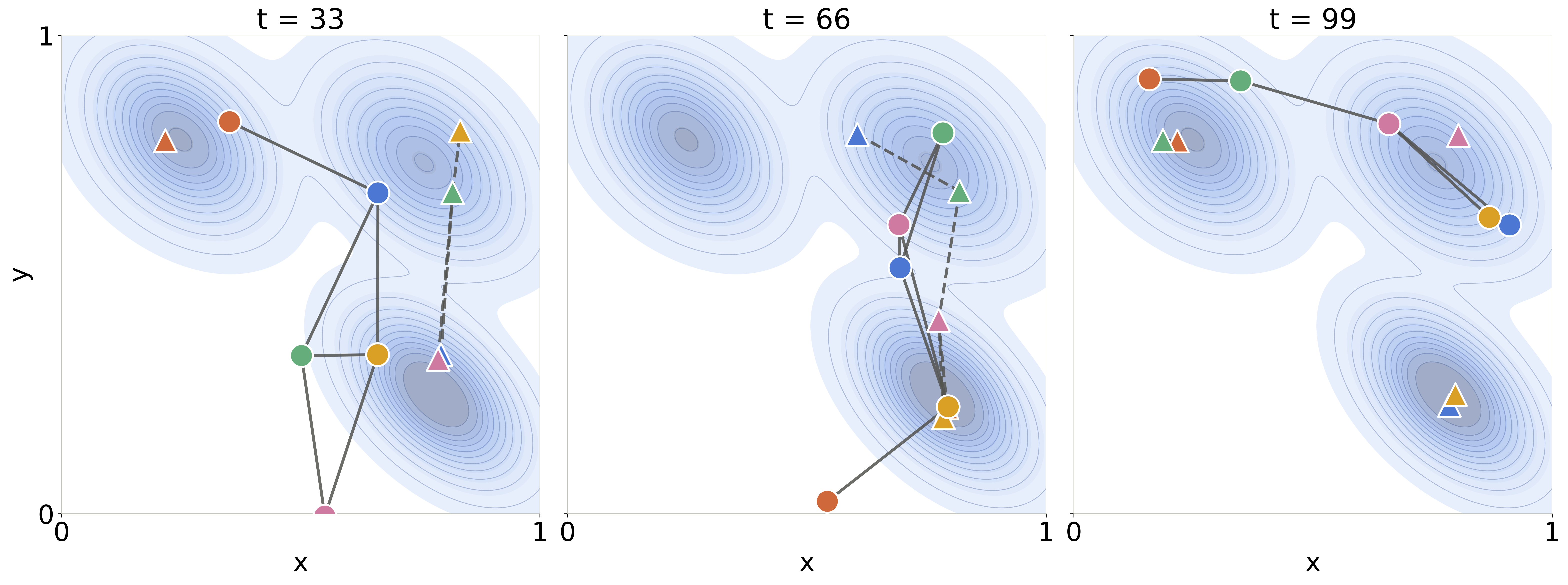}
    \caption{Swarm exploration  over time for 5-agent swarm with (circles) and without (triangles) connectivity constraints $r_{\textrm{conn}}=0.2$. Proposed connectivity-constrained exploration maintains network connectivity while achieving effective coverage of the environment, without imposing fixed formations or topologies.}
    \label{fig:swarm-over-time}
    \vspace{-5mm}
\end{figure}

\begin{figure*}[htb]
    \centering
    \begin{subfigure}[b]{0.225\textwidth}
        \centering
        \caption{Swarm Positions at $t=33$}

                \includegraphics[width=\linewidth]{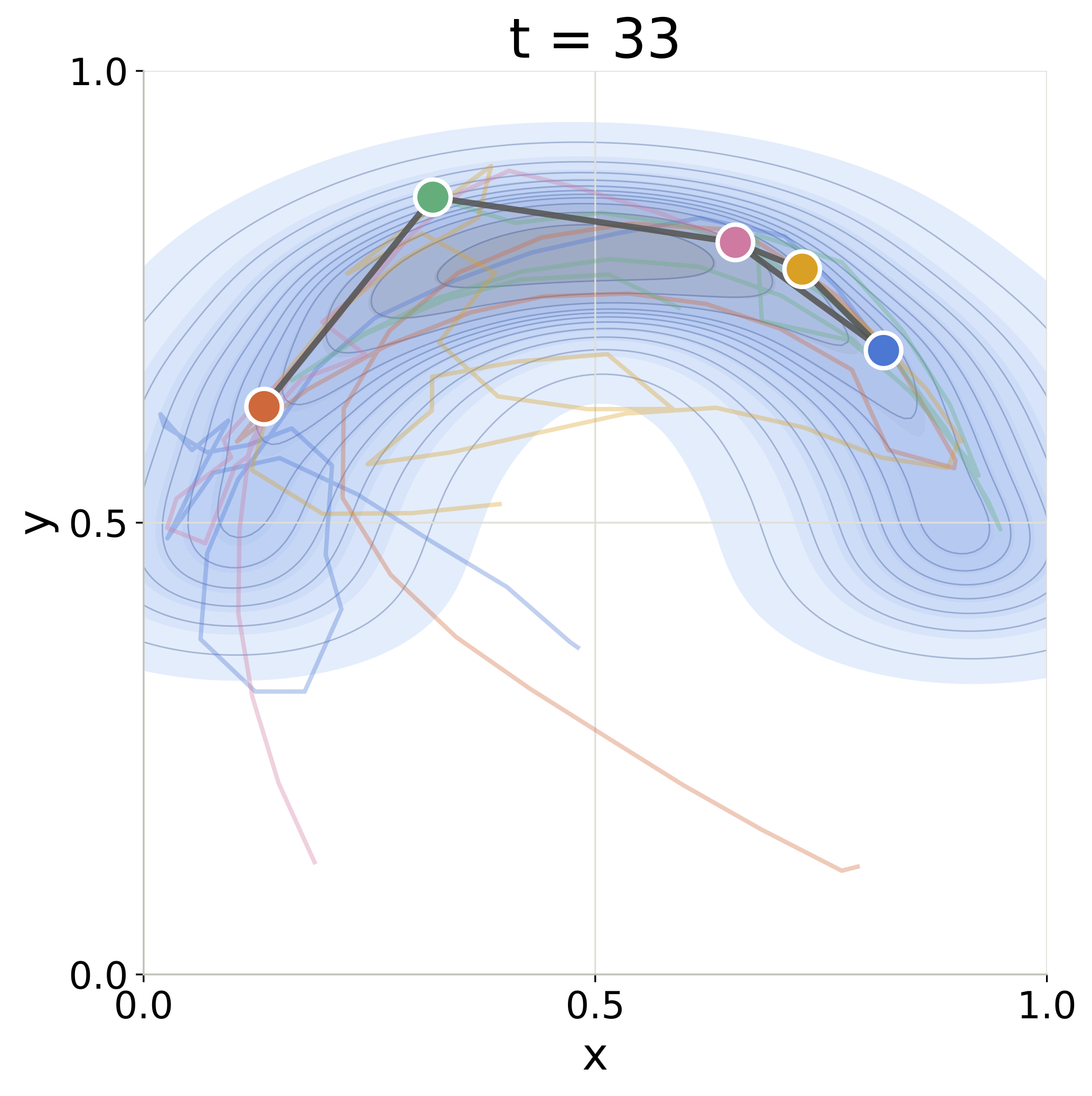}
        \label{fig:halfmoon-conn-over-time}
    \end{subfigure}
        \hfill
    \begin{subfigure}[b]{0.225\textwidth}
        \centering
        \caption{Fiedler over time}

                \includegraphics[width=\linewidth]{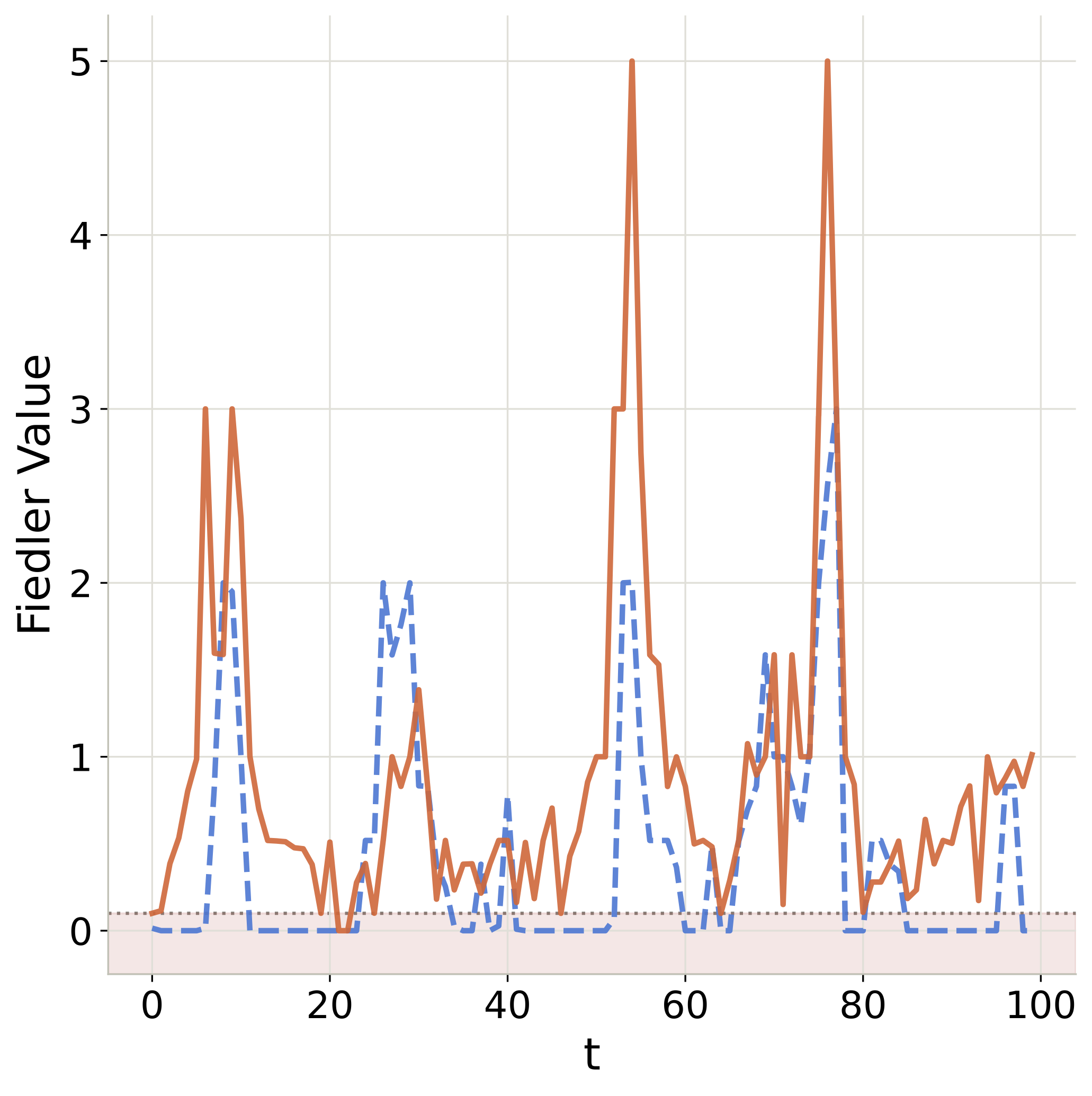}
        \label{fig:fiedler-over-time}
    \end{subfigure}
    \hfill
    \begin{subfigure}[b]{0.225\textwidth}
        \centering
        \caption{Max nearest-neighbor dist.}

                \includegraphics[width=\linewidth]{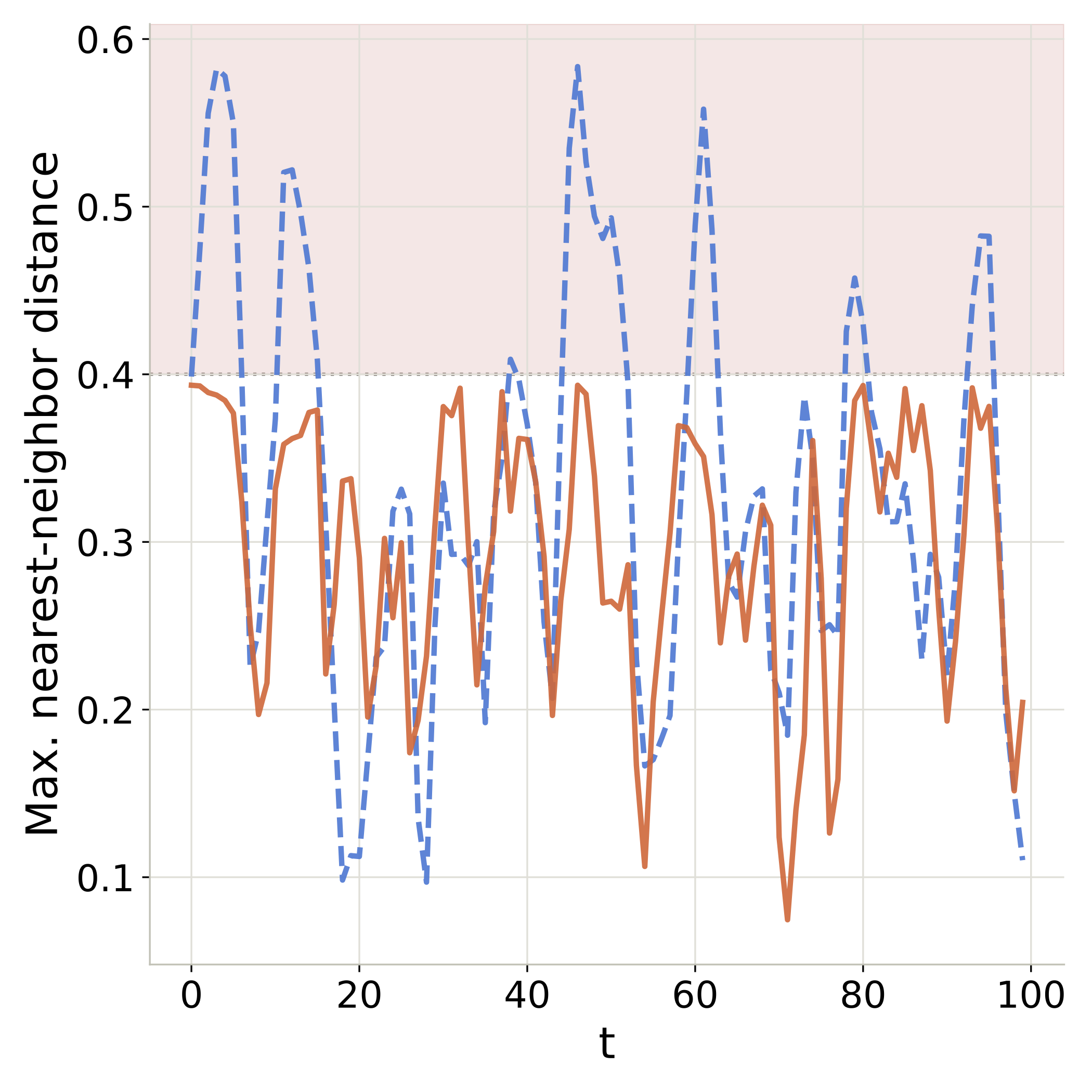}
        \label{fig:nn-over-time}
    \end{subfigure}
    \hfill
    \begin{subfigure}[b]{0.225\textwidth}
        \centering
        \caption{Ergodic metric}

                \includegraphics[width=\linewidth]{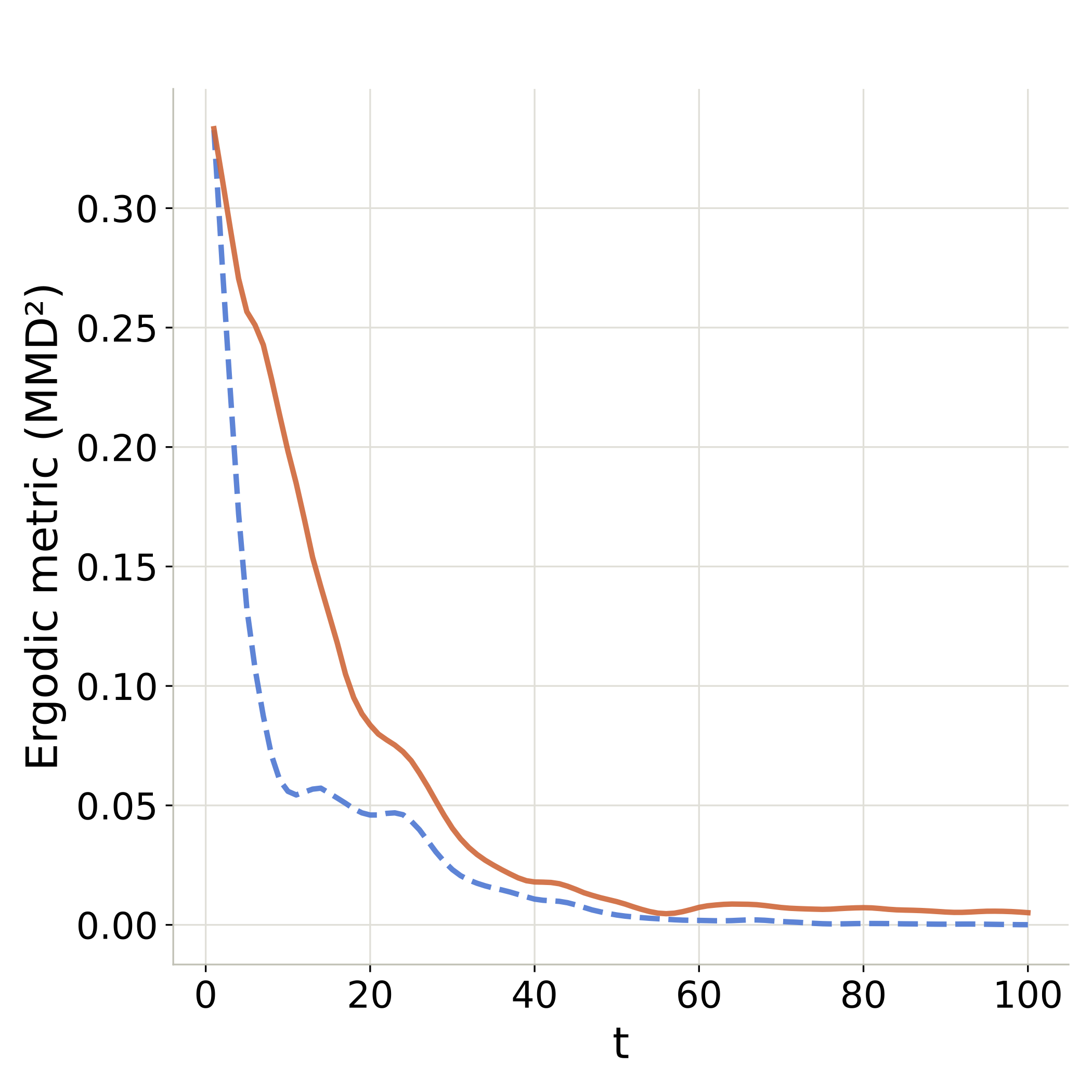}
        \label{fig:erg-over-time}
    \end{subfigure}
    \vspace{-3mm}
\caption{Connectivity and exploration performance for a 5-agent swarm. (a) Connectivity-aware exploration with $r_{\textrm{conn}}=0.2$. (b) Fiedler value relative to the connectivity threshold $\lambda_{\textrm{min}}=0.1$. The constrained swarm (orange) maintains connectivity, while the unconstrained swarm (blue) violates both limits; shaded regions indicate communication loss. (c) Maximum nearest-neighbor distance relative to the communication limit $2r_{\textrm{conn}}$.  (d) Both approaches converge to comparable ergodic performance by $T=100$.}
    \label{fig:connectivity-exploration-results}
    \vspace{-5mm}
\end{figure*}

\subsection{Graph-Based Formulation of Connectivity}

    To characterize the communication connectivity of the multi-robot system, we represent the swarm as a time-varying undirected graph $\mathcal{G}(t)=(\mathcal{V},\mathcal{E}(t))$, where $\mathcal{V}=\{1,\ldots,N\}$ denotes the set of $N$ robots and $\mathcal{E}(t)\subseteq\mathcal{V}\times\mathcal{V}$ denotes the set of active communication edges at time $t$.\footnote{In practice, the active edges are set based on network communications limitations, which are commonly modeled as a function of inter-robot distance.}
    Two robots $i,j\in\mathcal{V}$ are connected if there exists a path in $\mathcal{G}(t)$ between them. The graph is connected if a path exists between every pair of robots; otherwise, the graph is disconnected.

    To build this measure of connectivity, we set the path between two robots as length 1, i.e., they are the endpoints of a single edge connection and are characterized as adjacent nodes in the graph.
    Two robots $i$ and $j$ are adjacent if $(i,j)\in\mathcal{E}(t)$. The communication topology is represented by the adjacency matrix $\mathbf{A}(t)=[a_{ij}(t)]\in\mathbb{R}^{N\times N}$, where $a_{ij}(t)>0$ if $(i,j)\in\mathcal{E}(t)$ and $a_{ij}(t)=0$ otherwise, with $a_{ii}(t)=0$. The corresponding degree matrix, capturing the number of agents in communication to each agent at time $t$ is defined as
    \begin{equation}
    \mathbf{D}(t) = \operatorname{diag}\!\left(d_1(t),\ldots,d_N(t)\right), \qquad d_i(t)=\sum_{j=1}^{N}a_{ij}(t).
    \end{equation}

The graph Laplacian is then given by
\begin{equation}
\mathbf{L}(t)=\mathbf{D}(t)-\mathbf{A}(t).
\end{equation}

For an undirected graph, $\mathbf{L}(t)\succeq 0$ is symmetric positive semidefinite, with real, non-negative eigenvalues ordered as \begin{equation} 0=\lambda_1(\mathbf{L}(t)) \leq \lambda_2(\mathbf{L}(t)) \leq \cdots \leq \lambda_N(\mathbf{L}(t)). \end{equation}
The all-ones vector $\mathbf{1}_N$ is an eigenvector associated with $\lambda_1(\mathbf{L}(t))=0$. Importantly, the communication graph $\mathcal{G}(t)$ is connected if and only if \begin{equation} \lambda_2(\mathbf{L}(t))>0. \end{equation}

The second-smallest eigenvalue $\lambda_2(\mathbf{L}(t))$ is termed the \emph{algebraic connectivity}, or \emph{Fiedler value}, of the graph, and its associated eigenvector is the \emph{Fiedler vector}. Larger values of $\lambda_2(\mathbf{L}(t))$ generally correspond to more strongly connected graph topologies and greater robustness to graph cuts.
For a binary communication graph, the edge set $\mathcal{E}(t)$ changes discretely as communication links are formed or broken, making the resulting algebraic connectivity non-smooth with respect to the robot states $\mathbf{X}(t)$. In this work, we introduce a continuous relaxation of the communication graph that allows us to directly optimize the Fiedler value within a non-linear program.

\subsection{Information Gathering as Ergodic Exploration}

    In this work, we adopt ergodic exploration as a mechanism to induce persistent information gathering within a swarm of robots. Ergodic exploration seeks to generate trajectories whose time-averaged spatial statistics match a desired information distribution.Let $\mathcal{W}\subset\mathbb{R}^{d}$ denote the workspace, and let $\phi:\mathcal{W}\rightarrow\mathbb{R}^{+}$ denote a normalized target information distribution satisfying
    \begin{equation}
    \int_{\mathcal{W}}\phi(\mathbf{q})\,d\mathbf{q}=1.
    \end{equation}

Given a trajectory $\mathbf{x}(\cdot):[0,T]\rightarrow\mathcal{W}$, its time-averaged spatial visitation can be represented by the occupation measure
\begin{equation}
p_{\mathbf{x}}(\mathbf{q}) = \frac{1}{T}\int_{0}^{T} \delta\!\left(\mathbf{q}-\mathbf{x}(t)\right)\,dt,
\end{equation}
where $\mathbf{q}\in\mathcal{W}$ denotes a point in the workspace and $\delta(\cdot)$ is the Dirac delta function. A trajectory is ergodic with respect to $\phi$ if, in the infinite-time limit, its spatial visitation statistics converge to the target distribution.

Traditional ergodic exploration formulations quantify this discrepancy through a functional transform that induces a norm between the target distribution and the time-averaged spatial statistics of the trajectory over a finite time horizon. Let $F:\mathcal{W}\rightarrow\mathcal{H}$ denote a feature map into a functional space $\mathcal{H}$. The corresponding representations of the target distribution and trajectory are \begin{equation} \bar{\boldsymbol{\phi}} = \int_{\mathcal{W}} \phi(\mathbf{q})F(\mathbf{q})\,d\mathbf{q}, \qquad \bar{\mathbf{c}} = \frac{1}{T}\int_{0}^{T} F(\mathbf{x}(t))\,dt \end{equation}

where $F$ is the chosen functional transform. \footnote{A common choice is the Fourier basis functions or a reproducing kernel Hilbert space}

The ability of the trajectory $x(t)$ to gather information is then measured by a metric norm discrepancy between these coefficients,
\begin{equation}
\mathcal{I}(\mathbf{x}_{[0,T]}) = \left\| \bar{\mathbf{c}}-\bar{\boldsymbol{\phi}} \right\|_{\mathcal{H}},
\end{equation}

where $\mathbf{x}_{[0,T]}$ denotes the trajectory over the finite time horizon and $\|\cdot\|_{\mathcal{H}}$ denotes an appropriate norm in the functional space.
Prior works have explored various forms of norms and functional spaces to specify the ergodic metric.

In this work, we adopt the kernel-based Ergodic Maximum Mean Discrepancy (EMMD) formulation \cite{hughes_ergodic_2025}, which provides a differentiable sampling-based ergodic objective suitable for nonlinear trajectory optimization. While the original formulation considers a single-agent trajectory, we extend the EMMD objective to the collective multi-robot setting, as described in Section~\ref{sec:swarm-mmd-methods}.

 \section{Methods}
 \label{sec:swarm-mmd-methods}

 This work addresses the problem of exploring a bounded space with a multi-robot swarm  proportionally to a desired target spatial distribution and in such a way that all agents in the swarm are connected to at least one other agent. To do so, we employ ergodic exploration for enabling spatial coverage-based trajectory optimizatoin and properties from spectral graph theory to model and ensure swarm connectivity.
\subsection{Swarm Connectivity Model}

We model the communication topology of the swarm as a time-varying undirected graph $\mathcal{G}(t)=(\mathcal{V},\mathcal{E}(t))$. We assume that each robot has a communication radius $r$, such that a communication link is established between robots $i$ and $j$ when their Euclidean distance satisfies
\begin{equation}
\left\|\mathbf{x}_i(t)-\mathbf{x}_j(t)\right\|_2 \leq 2r.
\end{equation}
Based on this communication model, we construct a continuous relaxation of the adjacency matrix to enable the communication topology to be incorporated directly into trajectory optimization.

Given the collective swarm state
\begin{equation}
\mathbf{X}(t) = \begin{bmatrix} \mathbf{x}_1(t)^\top & \cdots & \mathbf{x}_N(t)^\top \end{bmatrix}^\top,
\end{equation}
we define the squared pairwise distance between robots $i$ and $j$ as \begin{equation}
\Delta_{ij}(t) = \left\|\mathbf{x}_i(t)-\mathbf{x}_j(t)\right\|_2^2.
\end{equation}
We construct a differentiable adjacency matrix $\mathbf{A}(t)=[a_{ij}(t)]\in\mathbb{R}^{N\times N}$ using a logistic relaxation of the communication condition,
\begin{equation}
a_{ij}(t) = \frac{1} {1+\exp\!\left[-\alpha\left(4r^2-\Delta_{ij}(t)\right)\right]}, \qquad i\neq j,
\end{equation} where $\alpha>0$ controls the sharpness of the transition between connected and disconnected robots. Since $\Delta_{ij}(t)=(2r)^2=4r^2$ at the communication boundary, $a_{ij}(t)$ smoothly transitions from values near one for robots within communication range to values near zero for robots outside the communication range. As $\alpha\rightarrow\infty$, this relaxation approaches the binary distance-based adjacency relation. Self-connections are excluded by setting \begin{equation} a_{ii}(t)=0, \qquad i=1,\ldots,N. \end{equation}
The weighted degree of robot $i$ is then
\begin{equation}
d_i(t) = \sum_{j=1}^{N}a_{ij}(t),
\end{equation}
from which the degree matrix is constructed as
\begin{equation}
\mathbf{D}(t) = \operatorname{diag} \left(d_1(t),\ldots,d_N(t)\right).
\end{equation}
The corresponding graph Laplacian is
\begin{equation}
\mathbf{L}(t) = \mathbf{D}(t)-\mathbf{A}(t).
\end{equation}

Connectivity is characterized through the algebraic connectivity of the communication graph. Specifically, $\lambda_2(\mathbf{L}(t))$ denotes the Fiedler value of the graph Laplacian. As introduced in the preliminaries, a positive Fiedler value indicates that the communication graph is connected, while larger values generally correspond to more strongly connected communication topologies.

\subsection{Extending Ergodic MMD Metric for Multi-Robot Systems}

We define a differentiable ergodic objective for swarm-based exploration based on the sampling-based measure introduced in \cite{hughes_ergodic_2025}.
Let $\phi:\mathcal{W}\rightarrow\mathbb{R}^{+}$ denote the normalized target information distribution over the workspace $\mathcal{W}$.
For trajectory optimization, we discretize the time horizon into $K$ samples $t_k$, $k=1,\ldots,K$, and represent the trajectory samples of robot $i$ as
\begin{equation}
\mathcal{S}_i = \left\{ \mathbf{x}_i(t_k) \right\}_{k=1}^{K}.
\end{equation}
The collective set of trajectory samples generated by the swarm is then defined as \begin{equation}
\mathcal{S} = \bigcup_{i=1}^{N}\mathcal{S}_i,
\end{equation}
such that $\mathcal{S}$ contains $N_{\mathrm{traj}}=NK$ trajectory samples.

A trajectory is ergodic with respect to $\phi$ when its temporal statistics match the spatial statistics of the target distribution, causing the robot to spend proportionally more time in regions with greater probability mass. Following \cite{hughes_ergodic_2025}, we quantify this discrepancy using the squared Maximum Mean Discrepancy (MMD). Let
\begin{equation}
\mathcal{Y} = \left\{ \mathbf{y}_{\ell} \right\}_{\ell=1}^{N_{\phi}}, \qquad \mathbf{y}_{\ell}\sim\phi,
\end{equation}
denote $N_{\phi}$ samples drawn from the target information distribution.
The MMD between the collective swarm trajectory samples $\mathcal{S}$ and the target distribution samples $\mathcal{Y}$ is
\begin{align}
J_{\mathrm{erg}} &= \operatorname{MMD}^{2}(\mathcal{S},\mathcal{Y}) \nonumber\\
&= \mathbb{E}_{\mathbf{x},\mathbf{x}'\sim\mathcal{S}} \left[k(\mathbf{x},\mathbf{x}')\right] -2\mathbb{E}_{\substack{\mathbf{x}\sim\mathcal{S}\\ \mathbf{y}\sim\mathcal{Y}}} \left[k(\mathbf{x},\mathbf{y})\right] \nonumber\\
&\quad+ \mathbb{E}_{\mathbf{y},\mathbf{y}'\sim\mathcal{Y}} \left[k(\mathbf{y},\mathbf{y}')\right].
\end{align}
Using the finite trajectory and target sample sets, this is approximated as \begin{align}
J_{\mathrm{erg}} &= \frac{1}{N_{\mathrm{traj}}^{2}} \sum_{a=1}^{N_{\mathrm{traj}}} \sum_{b=1}^{N_{\mathrm{traj}}} k(\mathbf{x}_a,\mathbf{x}_b) \nonumber\\
&\quad- \frac{2}{N_{\mathrm{traj}}N_{\phi}} \sum_{a=1}^{N_{\mathrm{traj}}} \sum_{\ell=1}^{N_{\phi}} k(\mathbf{x}_a,\mathbf{y}_{\ell}) \nonumber\\
&\quad+ \frac{1}{N_{\phi}^{2}} \sum_{\ell=1}^{N_{\phi}} \sum_{m=1}^{N_{\phi}} k(\mathbf{y}_{\ell},\mathbf{y}_{m}).
\end{align}
Here, the first term captures the distribution of the collective trajectory samples, the second measures their alignment with the target distribution, and the third depends only on the target distribution samples. Since the third term is constant with respect to the optimized swarm trajectory, it can be omitted during trajectory optimization.
We therefore define the information gathering objective as the swarm ergodic objective shown below
\begin{align}
\mathcal{I}(\mathbf{X}_{1:K}) &= J_{\mathrm{erg}}(\mathbf{X}_{1:K})\\ &= \frac{1}{N_{\mathrm{traj}}^{2}} \sum_{a=1}^{N_{\mathrm{traj}}} \sum_{b=1}^{N_{\mathrm{traj}}} k(\mathbf{x}_a,\mathbf{x}_b) \nonumber\\ &\quad- \frac{2}{N_{\mathrm{traj}}N_{\phi}} \sum_{a=1}^{N_{\mathrm{traj}}} \sum_{\ell=1}^{N_{\phi}} k(\mathbf{x}_a,\mathbf{y}_{\ell}),
\end{align} where the kernel $k(\cdot,\cdot)$ is specified as the radial basis function (RBF) kernel
\begin{equation}
k(\mathbf{x},\mathbf{y}) = \exp\left( -\frac{\|\mathbf{x}-\mathbf{y}\|_2^2}{2\sigma^2} \right),
\end{equation} with $\sigma>0$ denoting the kernel bandwidth.

 \begin{table}[tb]
    \centering
    \footnotesize
    \setlength{\tabcolsep}{4pt}
    \renewcommand{\arraystretch}{1.15}
    \begin{tabular}{@{}lcc@{}}
        \toprule
        \textbf{Metric} & \textbf{No Constraint} & \textbf{With Constraint} \\
        \midrule
        Final Erg. Metric (mean $\pm$ SD) & 0.0027 $\pm$ 0.0004 & 0.2749 $\pm$ 0.0323 \\
        Final Erg. Metric (median)        & 0.0027              & 0.2657              \\
        Final Erg. Metric (min--max)      & 0.0023--0.0037      & 0.2292--0.3458      \\
        Fiedler Violations (\%)           & 77.60               & 0.30                \\
        NN Distance Violations (\%)       & 43.40               & 0.20                \\
        \bottomrule
    \end{tabular}
\caption{Connectivity-constrained and unconstrained exploration across 10 trials with a 5-agent swarm and Gaussian target means $\boldsymbol{\mu}={(0.25,0.78),(0.78,0.25),(0.76,0.74)}$ over 100 timesteps.}
    \label{tab:mc_comparison}
\end{table}

\begin{figure}[tb]
    \centering
        \includegraphics[width=\linewidth, keepaspectratio]{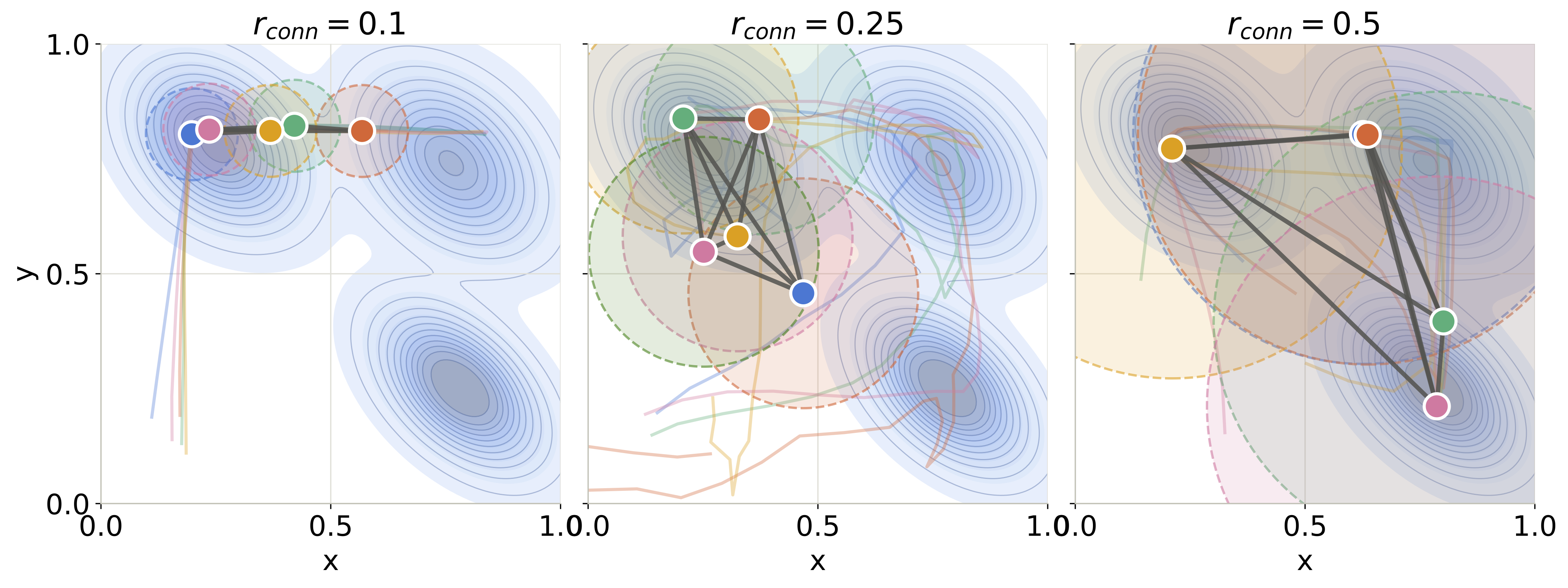}
    \caption{Comparison of swarm exploration for different connectivity radii, $r = [0.1, 0.25, 0.5]$. The proposed method adapts agent trajectories to maintain connectivity while maximizing exploration of the search space. Smaller connectivity radii require agents to remain closer together, resulting in more constrained exploration, whereas larger radii allow the swarm to spread further across the search space.}
    \label{fig:connrad_comparison}
    \vspace{-5mm}
\end{figure}
\subsection{Swarm Trajectory Optimization}
\label{sec:opt-method}
Using the same discretization, let $\mathbf{x}_{i,k}=\mathbf{x}_i(t_k)$ denote the state of robot $i$ at timestep $k$, where $k=0,\ldots,K$. We define the inter-timestep displacement of robot $i$ as
\begin{equation}
\Delta\mathbf{x}_{i,k} = \mathbf{x}_{i,k+1}-\mathbf{x}_{i,k}, \qquad k=0,\ldots,K-1.
\end{equation}
To penalize excessive robot motion, we define the cumulative displacement cost over the swarm trajectory as
\begin{equation}
J_{\mathrm{disp}}(\mathbf{X}_{0:K}) = \sum_{i=1}^{N} \sum_{k=0}^{K-1} \left\| \Delta\mathbf{x}_{i,k} \right\|_2^2.
\end{equation}
Using the swarm ergodic objective and the algebraic connectivity formulation defined above, we formulate the centralized swarm trajectory optimization problem as
\begin{equation}
\begin{aligned}
\min_{\mathbf{X}_{0:K}} \quad
& J_{\mathrm{erg}}(\mathbf{X}_{0:K})
+ J_{\mathrm{disp}}(\mathbf{X}_{0:K}) \\
\text{s.t.} \quad
& \mathbf{x}_{i,k}\in\mathcal{W},
&& i=1{:}N,\; k=0{:}K,\\
& \mathbf{x}_{i,0}=\mathbf{x}_{i}^{\mathrm{init}},
&& i=1{:}N,\\
& \|\mathbf{x}_{i,k+1}-\mathbf{x}_{i,k}\|_2^2
\leq \epsilon_{\mathrm{dist}}^2,
&& i=1{:}N,\; k=0{:}K-1,\\
& \lambda_2(\mathbf{X}_k)\geq\lambda_{\min},
&& k=0{:}K.
\end{aligned}
\label{eq:optimization}
\end{equation}
Here, $\epsilon_{\mathrm{dist}}>0$ specifies the maximum allowable inter-timestep displacement, while $\lambda_{\min}$ specifies the desired minimum normalized algebraic connectivity. The displacement cost penalizes the cumulative motion of the swarm, while the displacement constraint bounds the maximum motion permitted between consecutive timesteps. The connectivity constraint does not prescribe a specific swarm formation; rather, it allows the robots to adopt any configuration for which the communication graph satisfies the required algebraic connectivity threshold.

\begin{figure}[bt]
\vspace{-8mm}
    \centering
        \includegraphics[width=0.8\linewidth]{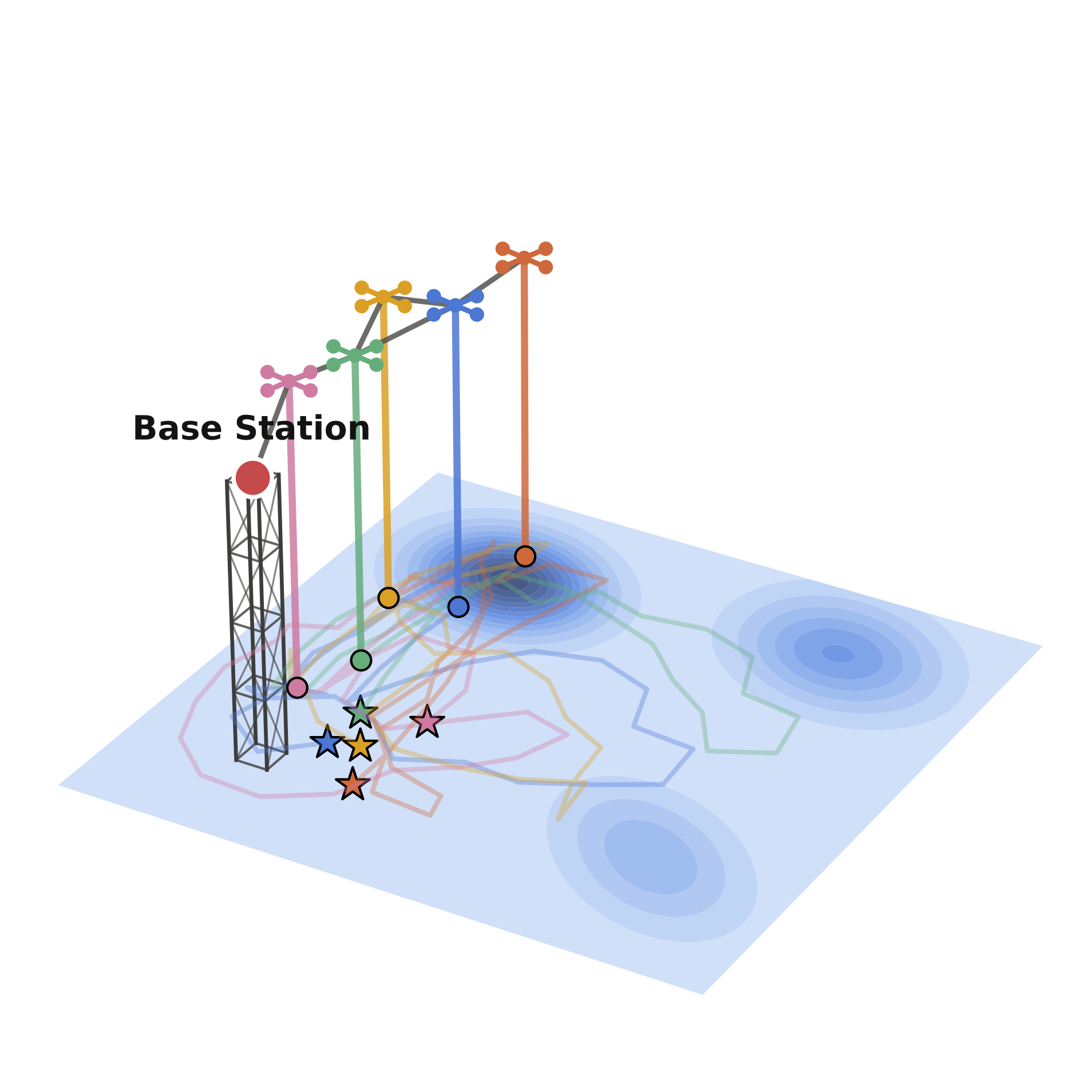}
    \caption{Swarm Exploration with Basestation Connectivity.}
    \label{fig:base_station_snapshot}
    \vspace{-6mm}
\end{figure}

The optimization problem can be solved with any off-the-shelf optimization solver. Here, the resulting constrained nonlinear optimization problem is solved using a nonlinear conjugate-gradient method with an augmented Lagrangian formulation for handling the constraints.

\begin{figure*}[tb]
    \centering
    \includegraphics[width=
    \linewidth]{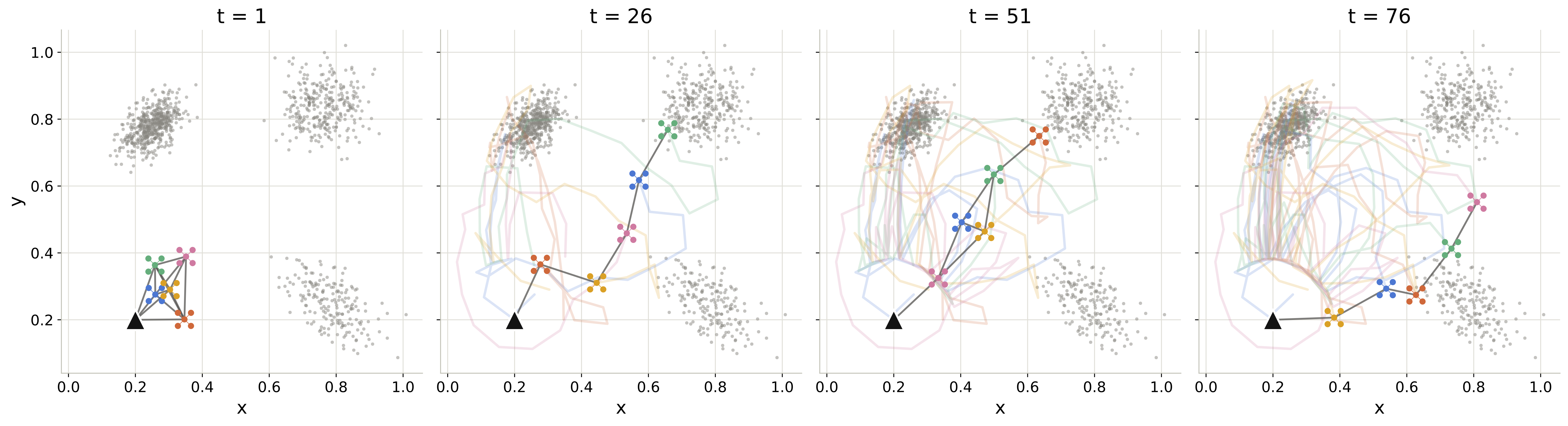}
    \caption{Robotic swarm exploring a target distribution (shown in grey) while maintaining communication with base station (triangle). Proposed framework naturally generates swarm formations to maintain connectivity with the basestation while enabling exploration of the workspace. }
    \label{fig:base_station}
    \vspace{-5mm}
\end{figure*}
 \section{Results}

We evaluate the proposed framework in terms of its ability to maintain swarm connectivity while performing ergodic exploration. We first examine the relationship between algebraic connectivity and swarm topology, followed by comparisons of connectivity-constrained and unconstrained exploration and an extension to base-station connectivity.

Figure~\ref{fig:fiedler-formations} illustrates the Fiedler value across representative communication topologies. Connected configurations satisfy $\lambda_2>0$ regardless of spatial formation, whereas $\lambda_2=0$ for disconnected graphs, including isolated-agent and separated-cluster configurations. Larger Fiedler values correspond to stronger connected topologies, demonstrating that $\lambda_2$ provides a formation-independent measure of global swarm connectivity.
Figure~\ref{fig:lambda-min} shows the effect of the minimum connectivity threshold $\lambda_{\min}$. Increasing $\lambda_{\min}$ requires stronger connected communication graphs, whereas lower values permit more weakly connected configurations. The threshold therefore provides a tunable parameter for regulating the connectivity maintained during trajectory optimization.

Figure~\ref{fig:swarm-over-time} demonstrates connectivity-constrained ergodic exploration for a five-agent swarm. The Fiedler constraint maintains a connected communication graph without prescribing a particular formation or inter-agent topology, allowing the swarm configuration to adapt as the robots explore the target distribution. Figure~\ref{fig:connrad_comparison} further demonstrates this behavior for different communication radii. Smaller radii require the robots to remain closer together, restricting their spatial dispersion, while larger radii permit greater separation during exploration.

Figure~\ref{fig:connectivity-exploration-results} compares representative trajectories generated with and without the connectivity constraint. Without the constraint, robots move toward regions of high exploration utility without regard to network connectivity, resulting in disconnected swarm configurations. In contrast, the proposed approach maintains a connected communication graph while exploring the target distribution.

Figure~\ref{fig:nn-over-time} provides an additional geometric measure of connectivity through the maximum nearest-neighbor distance across the swarm. The constrained trajectories remain within the allowable communication distance $2r$, consistent with the connectivity enforced by the Fiedler constraint. Unlike this pairwise distance measure, however, the Fiedler value directly captures global graph connectivity and provides a differentiable quantity that can be incorporated into trajectory optimization. Figure~\ref{fig:erg-over-time} shows the corresponding evolution of the collective ergodic metric, illustrating the effect of connectivity maintenance on exploration performance.

Table \ref{tab:mc_comparison} compares the final ergodic metric and connectivity measures across 10 trajectories generated with and without the proposed connectivity constraint. The unconstrained trajectory optimization achieves a lower final ergodic metric ($0.0027 \pm 0.0004$), but exhibits Fiedler violations for $77.6\%$ of trajectory points and nearest-neighbor distance violations for $43.4\%$, indicating frequent loss of swarm connectivity. The proposed connectivity-aware framework reduces these violations to $0.3\%$ and $0.2\%$, while achieving a final ergodic metric of $0.2749\pm0.0323$. These results demonstrate that maintaining near-continuous network connectivity constrains the achievable exploration performance, revealing the expected tradeoff between connectivity and ergodicity.

Finally, we extend the formulation to maintain connectivity with a fixed base station. The base station is represented as a static node at $\mathbf{x}_{\mathrm{BS}}\in\mathcal{W}$ and incorporated into the communication graph through the augmented swarm state \begin{equation} \mathbf{X}_{\mathrm{aug},k} = \begin{bmatrix} \mathbf{x}_{\mathrm{BS}}^\top & \mathbf{x}_{1,k}^\top & \cdots & \mathbf{x}_{N,k}^\top \end{bmatrix}^{\top}. \end{equation} The same Fiedler constraint is then applied to the resulting augmented communication graph. Figures~\ref{fig:base_station_snapshot} and~\ref{fig:base_station} demonstrate the resulting base-station-connected exploration. As robots move farther from the base station, intermediate robots naturally form communication chains that preserve a connected path between the base station and distant agents. This behavior emerges from the algebraic connectivity constraint without explicit formation or inter-agent spacing requirements, allowing the swarm to expand its exploration region while maintaining base-station connectivity.

\section{Conclusion}
This work presented a connectivity-aware ergodic exploration framework for multi-robot systems. We extended the sampling-based Ergodic MMD formulation to multi-robot swarms and incorporated a spectral graph-theoretic connectivity constraint based on the Fiedler value. This enables collective exploration of a desired spatial distribution while maintaining communication connectivity without prescribing a fixed formation or topology.

Simulation results demonstrate that the proposed method balances exploration performance and connectivity across varying conditions. By incorporating a base station as a static node in the communication graph, the framework additionally maintains connectivity between the swarm and a base station. This allows agents to explore beyond the base station's direct communication range, with relay-like chaining behaviors emerging naturally to preserve a connected communication path.

Future work will validate the framework on physical multi-robot systems and extend it to dynamic communication environments, including obstacles, intermittent communication, and moving base stations. We will also investigate decentralized implementations and human-in-the-loop control for dynamically modifying exploration objectives while preserving swarm connectivity.

\section*{Acknowledgements}
We acknowledge the use of Claude and ChatGPT to assist with grammar and text editing and to support code development for figure generation.

\bibliographystyle{IEEEtran}
\bibliography{references}

\end{document}